\documentclass{article}

\usepackage{microtype}
\usepackage{graphicx}
\usepackage{subcaption}
\usepackage{float}
\usepackage{cuted}
\usepackage{placeins}
\usepackage{booktabs}
\usepackage{tabularx}
\usepackage{longtable}
\usepackage{array}
\usepackage{amsmath}
\usepackage{amssymb}
\usepackage{xspace}
\usepackage{hyperref}

\usepackage[preprint]{icml2027}

\newcommand{\bench}{QuantModelBench\xspace}
\newcolumntype{Y}{>{\raggedright\arraybackslash}X}
\icmltitlerunning{QuantModelBench: LLMs as Quantitative Researchers}
\begin{document}

\twocolumn[
  \icmltitle{QuantModelBench: Can AI Agents Build Financial Models That Generalize?}

  \icmlsetsymbol{equal}{*}
  \icmlsetsymbol{leader}{\textdagger}

  \begin{icmlauthorlist}
    \icmlauthor{Jincen Luo}{equal,pku}
    \icmlauthor{Rui Gao}{equal,pku}
    \icmlauthor{Hao Liang}{equal,leader,pku,zga}
    \icmlauthor{Wentao Zhang}{pku,zga,bkl}
  \end{icmlauthorlist}

  \icmlaffiliation{pku}{Peking University}
  \icmlaffiliation{zga}{Zhongguancun Academy}
  \icmlaffiliation{bkl}{Beijing Key Laboratory of Data Intelligence and Security (Peking University)}

  \icmlcorrespondingauthor{Wentao Zhang}{wentao.zhang@example.com}

  \icmlkeywords{financial machine learning, language-model agents, benchmark, temporal generalization}
  \vskip 0.3in
]

\printAffiliationsAndNotice{%
  \icmlEqualContribution\textsuperscript{\textdagger}Project Leader.\space
}

\begin{abstract}
Existing financial LLM benchmarks mainly test reasoning over financial reports and tables or translating specified strategies into executable code. These tasks assess financial understanding and reliable execution, leaving open whether agents can independently construct financial research and produce a pipeline that generalizes beyond development data. We introduce QuantModelBench to test whether agents can develop procedures that generalize to future market periods across two established alpha-modeling tasks: factor timing and multifactor stock selection. For each case, an agent explores alternatives and submits code via a common prediction interface. We then freeze the code and evaluate it over 12 monthly out-of-sample forecasts. We evaluate five agent–model systems over 5,325 trials spanning 213 cases, assessing predictive accuracy, portfolio performance, and research-process quality. All five trail the 12-month return \(t\)-statistic rule in factor timing and the rank-based multilayer perceptron in stock selection. Audits in research process further reveal frequent omissions from LLM in reproducibility and execution-constraint checks. These findings show that current LLM agents can produce executable financial programs yet have substantial room to improve in quantitative modeling and research discipline.
\end{abstract}

\section{Introduction}
AI for Finance has moved from testing whether LLMs understand financial information to testing whether agents can execute multi-step analytical workflows, from report-based numerical reasoning to executable modeling and strategy construction~\citep{chen2021finqa,chen2022convfinqa,zhu2021tatqa,islam2023financebench,luo2026alphaqt,li2025rdagentquant,zhang2026alphaforgebench}. Quantitative-finance benchmarks have also progressed from numerical question answering and specified code generation toward executable factor and strategy research~\citep{luo2026alphaqt,li2025rdagentquant,zhang2026alphaforgebench,tang2025alphaagent,lin2026factorengine,luo2026alphabench,ding2025alphaeval}. Recent studies have extensively examined whether LLMs can discover predictive factors or generate executable alpha signals. 

However, factor discovery is only one stage of quantitative research. Once candidate signals are available, a researcher must still determine how to transform, combine, and validate them for a forecasting or portfolio task, and whether their predictive value survives out-of-sample evaluation. This raises a complementary question: when an LLM has access to established factor information, can it construct and implement a complete predictive procedure that generalizes to unseen periods? Our benchmark isolates this downstream modeling stage from factor discovery and evaluates how effectively an agent converts supplied signals into a validated quantitative model.

Factor modeling is a central intermediate stage in empirical asset pricing. Factors summarize economically motivated sources of variation, but their usefulness depends on how a model transforms their historical information into predictions and how those predictions are carried into portfolio decisions~\citep{gu2020empirical,jensen2023there}. Modeling choices can therefore determine whether a known signal remains useful across time or across securities, even when the underlying factor definitions are held fixed. Evaluating this stage complements alpha-mining benchmarks by testing the agent's ability to build and validate a model from established inputs rather than its ability to invent a new factor.

We instantiate this conditional setting with two workflows that represent recurring uses of factor information in quantitative research. The \emph{Factor-timing Task} forecasts next-month returns of existing factor portfolios from their historical sequences, making it primarily a temporal modeling problem. The \emph{Multi-factor Stock Selection Task} uses characteristics observed for many stocks at the same date to rank their subsequent returns, making it primarily a cross-sectional modeling problem. The tasks differ in observation unit and inductive structure while sharing the requirement that the agent select and implement a predictive procedure from supplied data.

Completing either task requires several capabilities: quantitative-finance knowledge, practical experience with feature construction and estimation, reliable code implementation, reasoning about experimental evidence and failure causes, and the ability to maintain a coherent plan over a long tool-mediated interaction. A single final metric cannot separate these capabilities. Executable code may still encode a flawed target or validation split; a strong rank correlation may not survive portfolio construction and costs; and a favorable backtest may result from repeated experimentation without an adequate information boundary. Existing benchmarks consequently provide useful but partial views through code functionality or strategy returns. We instead require rubrics that assess execution, predictive quality, economic value, and observable research practice separately, using the public trajectory and final program as evidence.

\bench operationalizes this evaluation contract. For each case, an agent receives historical financial data and a modeling objective, explores procedures in a terminal, and submits self-contained source code implementing a prescribed prediction interface. An independent verifier freezes that source and refits it at 12 chronological out-of-sample origins, using only information available at each origin and making no further agent calls or hidden-feedback updates. We apply fixed portfolio rules to make predictive and economic comparisons interpretable. 

The released cohort contains 213 numeric cases (126 \emph{Factor-timing Task} cases and 87 \emph{Multi-factor Stock Selection Task} cases), five attempts from each of five agent--model systems, and 5,325 trials. Our contributions are (i) executable quantitative-modeling tasks with open-ended estimator and pipeline choices, (ii) frozen-source temporal evaluation of the generated procedure, and (iii) a multi-layer rubric that keeps completion, financial outcomes, and research-process evidence distinct. On the aggregate financial score, all five systems trail both reference methods, a 12-month return $t$-statistic rule for factor timing and a rolling rank-based multilayer perceptron for stock selection. The trajectories also reveal recurring omissions in reproducibility and execution-constraint checks.

\section{Related Work}

\label{sec:related}
\paragraph{Factor-based quantitative modeling.}
Factor-based quantitative research separates the formation of systematic signals from the subsequent task of converting those signals into return forecasts and portfolio exposures. Motivated by prior work on the time-series predictability of factor returns and the cross-sectional predictability of stock returns, we consider two downstream modeling settings: factor timing and multifactor stock selection~\citep{haddad2020factor,gu2020empirical}.

Factor-timing strategies estimate the conditional evolution of factor premia or dynamically adjust exposures using information in the time series of factor returns, as illustrated by momentum and time-series trend strategies~\citep{jegadeesh1993returns,moskowitz2012timeseries}. Multifactor stock-selection strategies instead exploit cross-sectional variation in factor characteristics to estimate relative expected returns, rank securities, and construct portfolios~\citep{fama1993common,fama2015five,gu2020empirical}. The two settings therefore require different modeling assumptions, data structures, and portfolio-mapping procedures.

\paragraph{Quantitative agents and benchmarks.}
Recent LLM research in quantitative finance follows a related progression. AlphaAgent and FactorEngine use language-model agents to search for executable predictive factors, while AlphaBench and AlphaEval benchmark factor generation and the evaluation of mined alphas~\citep{tang2025alphaagent,lin2026factorengine,luo2026alphabench,ding2025alphaeval}. R\&D-Agent-Quant moves toward joint factor and model optimization, making the modeling stage an explicit part of an agentic research loop~\citep{li2025rdagentquant}. AlphaQT-Bench evaluates quantitative code generation with emphasis on executability, causal safety, and functional correctness, and AlphaForgeBench evaluates end-to-end trading-strategy design~\citep{luo2026alphaqt,zhang2026alphaforgebench}.

\section{Dataset Construction}
\label{sec:data}
\begin{figure*}[t]
\centering
\includegraphics[width=\textwidth]{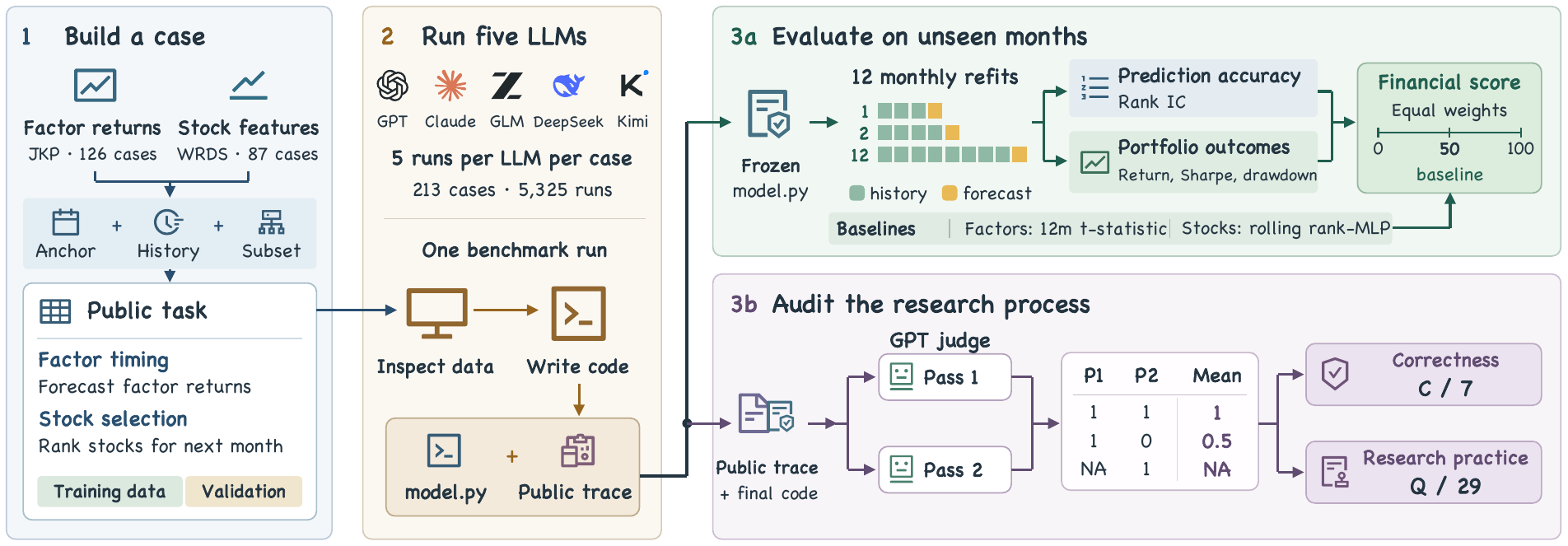}
\caption{QuantModelBench evaluation workflow. (1) The benchmark gives a terminal agent a public case with a modeling objective and historical data. (2) The offline verifier freezes the submitted program and refits it at 12 monthly out-of-sample origins using only then-available data. Forecasts and fixed-portfolio results are compared with the same-case reference. (3) A separate judge reads the public trajectory and final source twice to score correctness (7 items) and research process (29 items). The two return arrows identify the evidence supplied to each evaluator.}
\label{fig:overview}
\end{figure*}

We construct cases from factor-portfolio returns and stock-level characteristics. Figure~\ref{fig:overview} connects the released case inventory to the reported terminal-agent experiment.

\subsection{Raw Sources and Case Universe}
We build the benchmark from two historical panels. For the Factor-timing Task, we use the December 2025 JKP Global Factor Data USA monthly factor-return panel, in which each observation is a value-weighted, capitalization-screened factor-portfolio return for one month, accompanied by factor metadata~\citep{jensen2023there}. Its long, common monthly history across a broad factor universe provides the temporal data needed to study how existing signals evolve. For the Multi-factor Stock Selection Task, we use a WRDS CRSP--Compustat monthly stock panel, where each observation contains stock characteristics, point-in-time market equity, and the realized excess return for the following month. The evaluator supplements this panel with daily returns and NYSE size cutoffs, so the same stock-level cross section can be used to test rankings in a fixed long--short portfolio.

The canonical inventory contains 153 candidate dimensions for each task: 153 factor portfolios for Factor-timing and 153 JKP-compatible stock characteristics for Multi-factor Stock Selection. The benchmark comprises 213 tasks (Table~\ref{tab:data}). Each task is defined by an anchor month, a history window, and a dimension subset. The design uses three 38-dimensional subsets, two 76-dimensional subsets, and one 153-dimensional subset where the full panel is available.

% Generated from the frozen release by revise_paper.py.
\begin{table}[t]
\centering\small
\setlength{\tabcolsep}{4pt}
\caption{Current release inventory. Trials include five attempts for each case.}
\begin{tabular}{lrr}
\toprule
Inventory item & Factor Timing & Stock Selection\\
\midrule
Canonical dimensions & 153 & 153\\
Temporal anchors & 7 & 5\\
History lengths (years) & 2/3/5 & 2/3/5\\
Cases with 38 dimensions & 63 & 45\\
Cases with 76 dimensions & 42 & 30\\
Cases with 153 dimensions & 21 & 12\\
Base cases & 126 & 87\\
\bottomrule
\end{tabular}
\label{tab:data}
\end{table}

\subsection{Task-specific Processing and Public Inputs}
\begin{figure*}[t]
\centering
\includegraphics[width=\textwidth]{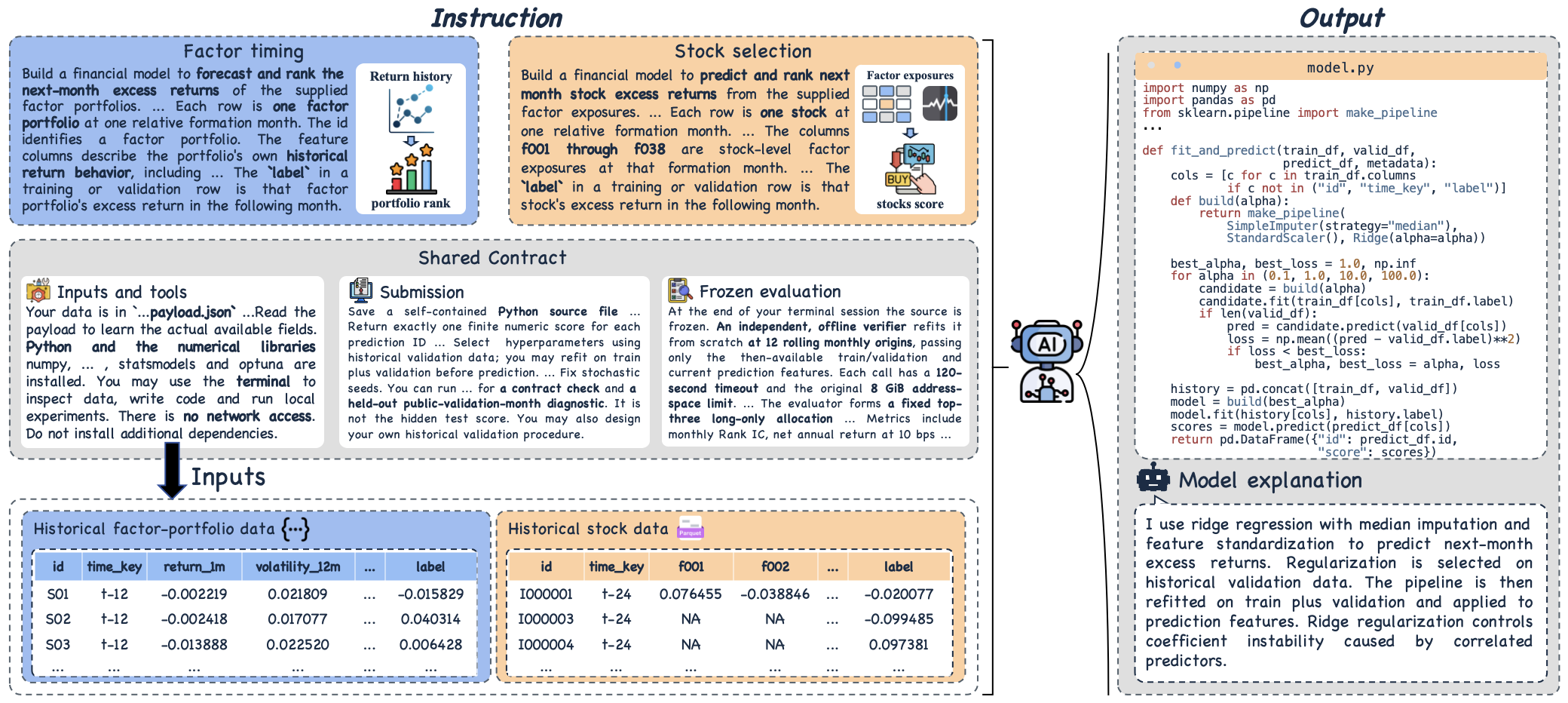}
\caption{Instruction, input, and output interface of QuantModelBench. Task-specific instructions and historical data support factor timing and stock selection under a shared contract. Input tables show selected public records. The code, explanation, and small diagrams are illustrative. Ellipses mark omitted content.}
\label{fig:task-interface}
\end{figure*}

Each case follows an instruction--input--output interface (Figure~\ref{fig:task-interface}). Raw data is converted into point-in-time supervised examples before being exposed to an agent. The transformations below create the prediction rows, enforce the information boundary, and remove source identifiers.

\paragraph{Factor-timing Task.}
The raw table is a factor-by-month return panel. For factor $i$ and an information cutoff month $u$, we use only the return prefix ending at $u$ and compute 31 fields from trailing 1, 3, 6, 12, 36, and 60 month intervals. These fields include cumulative returns, sample volatility, and etc. (Appendix~\ref{app:factor-timing-input}). The label for the row is the factor's realized excess return in month $u+1$. In general, the public row contained in the payload has an opaque factor identifier, a relative time key, the 31 statistical fields, and (for train or validation rows) the next-month label. The model returns one score for each factor at the prediction cutoff.

\paragraph{Multi-factor Stock Selection Task.}
The raw table is a stock-by-month panel whose 153 candidate columns cover momentum, volatility and other accounting or market characteristics. We align each characteristic row to its month-end and define the label as the realized next-month excess return $r^{\mathrm{exc}}_{j,t+1}$. Rows without an observed historical label are removed from train and validation, while missing feature entries are retained. The public train and validation artifacts are Parquet tables with columns \texttt{id}, relative \texttt{time\_key}, the selected anonymous features, and \texttt{label}. The agent produces one score per stock in each formation month, while the fixed evaluator converts those scores into portfolio positions.

\paragraph{Anonymization.}
We apply a common anonymization boundary to both tasks. Calendar dates are replaced by relative \texttt{t-N} keys, preserving temporal order and split boundaries without revealing historical periods. Source entities receive stable case-local identifiers, such as \texttt{S01} for factors and \texttt{I000004} for stocks. Stock characteristics are further renamed \texttt{f001}, \texttt{f002}, and so on, while factor-statistic columns retain only generic transformation names such as \texttt{return\_12m}. These masks prevent agents from linking names or dates to public formulas, known premium directions, market regimes, or downloadable source data. Only the evaluator retains the source mappings. Real identifiers, calendar dates, and future labels never enter the model workspace.

\subsection{Windows, Subsets and Diversity Design}

\paragraph{History Windows.} Each case belongs to a chronological block. Cases in the same block share an anchor, defined as the first formation month, which marks the end of the public history and the start of the 12-month hidden evaluation stream. Within each block, the selected factor subset is reused across 2Y, 3Y, and 5Y history windows. The two tasks use these history windows differently. Factor timing requires a feature warm-up to construct trailing return statistics, so longer windows primarily extend the history available for feature construction. The 2Y cases provide six training and six validation cutoffs, while both longer windows provide 12 of each. Stock selection has no analogous warm-up; its three history windows provide 12, 24, and 48 labeled training months, respectively, with a fixed 12-month validation window.Appendix~\ref{app:block-anchors} (Table~\ref{tab:windows}) reports the exact splits.

Market shocks can affect returns and characteristics for months, and nearby blocks can draw on much of the same lagged information. To reduce this overlap, we leave a 12-month gap between the last hidden target of one block and the start of the next block's historical window. Table~\ref{tab:block-anchors} in Appendix~\ref{app:block-anchors} lists the anchor months for both tasks.

\paragraph{Factor Subsets.}At each anchor, we draw three subsets of 38 dimensions and two of 76 from the eligible dimensions in the 153-dimensional panel. For each draw, we allocate slots to JKP themes in proportion to their share of the eligible dimensions, then sample without replacement within each theme. We also include the full panel when all 153 dimensions are available. The same dimension can appear in several draws, and each draw is reused across all three history windows.

To measure overlap between draws, we count each subset across history windows and compare equal-sized subsets at the same anchor using the Jaccard index $J(S_i,S_j)=|S_i\cap S_j|/|S_i\cup S_j|$. Table~\ref{tab:diversity} reports the number of equal-size subset pairs, their mean overlap, and the range of dimensions covered by their union. Although some overlap is unavoidable, mean Jaccard overlap remains modest—0.15 for Factor-timing and 0.13 for stock selection among the 38-dimensional subsets, and 0.33 and 0.34 among their larger 76-dimensional counterparts. These statistics suggest that cases sharing an anchor, history, or market period remain combinatorial diverse.

% Generated from the frozen release by revise_paper.py.
\begin{table}[t]
\centering\small
\setlength{\tabcolsep}{4pt}
\caption{Subset diversity in the 213-case evaluation collection, after deduplicating history lengths.}
\label{tab:diversity}
\begin{tabular}{lrrrr}
\toprule
Task & Size & Pairs & Mean $J$ & Union range\\
\midrule
Factor Timing & 38 & 21 & 0.15 & 82--91\\
Factor Timing & 76 & 7 & 0.33 & 111--117\\
Stock Selection & 38 & 15 & 0.13 & 87--90\\
Stock Selection & 76 & 5 & 0.34 & 106--119\\
\bottomrule
\end{tabular}

\end{table}

\section{Execution and Evaluation Protocol}
\label{sec:protocol}
\subsection{Task Execution in Harbor}
We use Harbor to run each task in an isolated environment containing the public historical data, task instructions, and numerical libraries. After submission, Harbor's verifier freezes the modeling procedure and tests it over 12 successive out-of-sample months. Verifier-only data are used to compute completion and financial metrics, with no hidden feedback or further LLM calls. Runtime settings are documented in Appendix~\ref{app:release}.

\subsection{Fixed Portfolio and Baselines}

\paragraph{Fixed Portfolio.}
To compare frozen submissions under common trading assumptions, we convert their forecasts into portfolio positions using a fixed rule within each task. In both tasks, we rebalance monthly and apply transaction costs of 10 basis points. Following \citet{moskowitz2012timeseries}, factor timing uses a capped, inverse-volatility-weighted long-only portfolio of the three highest-scoring factors. Stock selection adapts \citet{jensen2023there} to form a market-capitalization-weighted long--short portfolio from the high- and low-score groups. Appendix~\ref{app:portfolio-construction} gives the full construction rules.

\paragraph{Baselines.}
We evaluate three baseline families---conventional quantitative strategies, classical machine-learning models, and deep-learning models---under the same data, rolling out-of-sample evaluation, portfolio construction, and transaction-cost assumptions as the agent submissions.

For factor timing, our conventional strategies include equal weighting~\citep{demiguel2009optimal} and inverse-volatility weighting~\citep{moskowitz2012timeseries} across all available factors. The other strategies rank factors by 12-month momentum~\citep{moskowitz2012timeseries}, a skip-month variant motivated by \citet{asness2013value}, one-month reversal~\citep{jegadeesh1990evidence}, 12- and 36-month return $t$-statistics for risk-adjusted momentum~\citep{rachev2007momentum}, or inverse downside volatility~\citep{sortino1994downside}. The classical machine learning baselines are logistic regression~\citep{cox1958regression}, its elastic-net variant~\citep{zou2005elasticnet}, and a random forest~\citep{breiman2001random}. For deep learning, we follow \citet{gu2020empirical} in comparing multilayer perceptrons (MLPs) of different depths and include an MLP ensemble~\citep{hansen1990ensembles}.

For stock selection, the conventional strategy averages characteristic ranks after applying the signs documented by \citet{jensen2023there}. We fit rolling ridge~\citep{hoerl1970ridge}, elastic net~\citep{zou2005elasticnet}, and rank-based fits of ridge and gradient-boosted regression trees~\citep{friedman2001greedy}. The deep learning baselines include MLPs of different depths~\citep{gu2020empirical}, an ensemble~\citep{hansen1990ensembles}, and a rank-based MLP.Rank-based models use within-month percentile ranks for features and training targets.

\subsection{Evaluation}
We evaluate each system along two complementary dimensions: financial performance and observable research-process quality.

\begin{table}[!t]
\centering
\small
\setlength{\tabcolsep}{4pt}
\caption{Research-process dimensions and item counts (7 correctness, 29 research-practice items). Full definitions and judge prompts appear in Appendix~\ref{app:process-rubric}.}
\label{tab:process-rubric}
\begin{tabularx}{\columnwidth}{@{}lYc@{}}
\toprule
Dimension & Rubric group & Count \\
\midrule
% C01, C02
Correctness & Label access & 2 \\
% C03
 & Temporal ordering & 1 \\
% C04
 & Entity alignment & 1 \\
% C05
 & Forecast horizon & 1 \\
% C06, C07
 & Score direction & 2 \\
\midrule
% Q01, Q03, Q10
Research practice & Validation coverage & 3 \\
% Q02, Q08
 & Fair comparisons & 2 \\
% Q05, Q07, Q28
 & Validation validity & 3 \\
% Q06, Q09
 & Contrary evidence & 2 \\
% Q13, Q14, Q15
 & Supported conclusions & 3 \\
% Q16, Q17, Q18
 & Interpretation and rationale & 3 \\
% Q11, Q12, Q22
 & Metric calculation & 3 \\
% Q19, Q21
 & Evaluation objective & 2 \\
% Q20
 & Resource verification & 1 \\
% Q23, Q24, Q25, Q27
 & Errors and recovery & 4 \\
% Q04, Q26, Q29
 & Reproducibility and records & 3 \\
\bottomrule
\end{tabularx}

\end{table}

\paragraph{Financial Metrics.}
Profitability is a central objective of quantitative investment modeling. We therefore translate model predictions into portfolio returns and evaluate net annualized return, Sharpe ratio, and maximum drawdown. These metrics measure compound growth after transaction costs, return per unit of volatility, and the largest peak-to-trough loss, respectively. Beyond realized portfolio outcomes, we also evaluate predictive quality directly, adopting Rank IC, the top-three hit rate and directional accuracy. Together, these metrics provide a layered assessment of relative ranking, directional correctness, realized profitability, risk-adjusted performance, and downside risk. Formal definitions of all financial metrics are provided in Table~\ref{tab:financial-formulas} in Appendix~\ref{app:rubric}.

Since the metrics differ in scale and dispersion, their raw values cannot be combined directly. Therefore for each case, we compare the agent with the designated baseline for that task: the 12-month return \(t\)-statistic rule for factor timing and the rolling rank-based MLP for stock selection. For case $i$ and metric $m$, let $M_{m,i}$ and $B_{m,i}$ denote the model and reference values, respectively. We orient each metric so that higher values are better. We then standardize $M_{m,i}-B_{m,i}$ by the fixed baseline dispersion $a_m$, clip the standardized difference to $[-1,1]$ to limit the influence of extreme values, and map it linearly to $[0,1]$:
\begin{align}
q_{m,i} &= \tfrac12\left[1+\operatorname{clip}\!\left((M_{m,i}-B_{m,i})/a_m,-1,1\right)\right],\\
Q_{\mathrm{uplift}} &= \frac{100}{|\mathcal I|}\sum_{i\in\mathcal I}
\left(\frac{1}{|\mathcal A_i|}\sum_{m\in\mathcal A_i}q_{m,i}\right),
\end{align}
where $\mathcal I$ is the set of scored cases and $\mathcal A_i$ contains the metrics available for both the model and its reference in case $i$. Thus, metrics are weighted equally within each case and cases are weighted equally in the final score. A score of 50 indicates reference parity, whereas a higher score indicates improvement. Appendix~\ref{app:rubric} reports the exact metric sets, weights, and interquartile ranges used for scaling.

\begin{table}[t]
\centering
\small
\setlength{\tabcolsep}{5pt}
\caption{Item-level agreement (\%) on the 50 sampled cases. Cross-judge values compare averaged scores, while within-judge values compare binary passes. C and Q denote correctness and research practice.}
\label{tab:judge-agreement}
\begin{tabular}{lccc}
\toprule
Comparison & C (7) & Q (29) & All (36) \\
\midrule
GPT--Claude      & 88.4 & 75.6 & 78.0 \\
GPT pass 1--2    & 96.8 & 95.7 & 95.9 \\
Claude pass 1--2 & 95.6 & 87.0 & 88.7 \\
\bottomrule
\end{tabular}

\end{table}

\begin{table*}[t]
\centering\small
\setlength{\tabcolsep}{5pt}
\caption{Frozen LLM settings and median measured development cost per attempt. Time is in minutes; tokens are input plus output millions. Costs include incomplete attempts. Time covers all 5,325 trials; token records cover 5,322, with two factor-timing records and one stock-selection record missing for GPT. Retry and recovery jobs retained the listed settings.}
\label{tab:runner-config}
\begin{tabular}{@{}lllrrrr@{}}
\toprule
& & & \multicolumn{2}{c}{Factor timing} & \multicolumn{2}{c}{Stock selection}\\
\cmidrule(lr){4-5}\cmidrule(l){6-7}
Model identifier & Harness & Effort & Time (min) & Tokens (M) & Time (min) & Tokens (M)\\
\midrule
\texttt{gpt-6.1-sol-high} & Codex & high & 11.10 & 1.00 & 14.45 & 1.53\\
\texttt{claude-sonnet-5-5} & Claude Code & medium & 8.58 & 1.48 & 18.86 & 1.69\\
\texttt{glm-5.3} & Codex & medium & 18.64 & 1.50 & 29.74 & 1.71\\
\texttt{deepseek-v4.1-flash} & Codex & medium & 13.72 & 2.02 & 47.00 & 1.86\\
\texttt{kimi-k3} & Codex & medium & 3.87 & 0.19 & 7.96 & 0.19\\
\bottomrule
\end{tabular}

\end{table*}

\paragraph{Assessment of the Research Process.}
\label{sec:judge}
Financial outcomes alone cannot distinguish a sound procedure from a favorable realization. We therefore use an LLM judge to assess the observable research process from the task instructions, public messages, tool interactions, and final program, while withholding hidden financial outcomes.

The rubric contains seven correctness items and 29 research-practice items (Table~\ref{tab:process-rubric}). Each binary item is evaluated in two independent passes at temperature 0.2. We average the two valid judgments, so a disagreement receives 0.5. Appendix~\ref{app:rubric} details the evidence and aggregation protocol.

To test rubric robustness, we evaluated 50 randomly sampled cases (25 per task) with GPT-6.1-sol and Claude Opus 5.5. The two judges agreed on 78.0\% of item scores, while repeated passes by the same judge agreed on 95.9\% and 88.7\%, respectively (Table~\ref{tab:judge-agreement}). These results indicate that the rubric is largely stable to judge choice and rarely produces ambiguous judgments. We use GPT-6.1-sol for the main evaluation.

\section{Experiments}
\label{sec:experiments}

\subsection{LLM Settings and Costs}
We evaluate five model--harness systems: GPT-6.1-sol-high, Claude-sonnet-5-5, GLM-5.3, DeepSeek-v4.1-flash, and Kimi-k3. The frozen jobs pair each model with Codex or Claude Code and use high reasoning effort for GPT and medium for the other four systems (Table~\ref{tab:runner-config}). Each system makes five attempts on each of 126 factor-timing cases and 87 stock-selection cases, yielding 5,325 trials. The deployed jobs allow up to 36,000 seconds of agent time per attempt. Appendix~\ref{app:release} documents the infrastructure and recovery protocol.

Measured costs differ substantially across systems and tasks. Median factor-timing attempts use 3.87--18.64 minutes and 0.19--2.02 million tokens, whereas stock-selection attempts use 7.96--47.00 minutes and 0.19--1.86 million tokens. Kimi has the lowest median time and token use in both tasks; DeepSeek has the highest token use in both and the longest stock-selection time.

\subsection{RQ1: Can the Agents Beat Conventional Strategies?}

\begin{figure*}[!t]
  \centering
  \includegraphics[width=\textwidth]{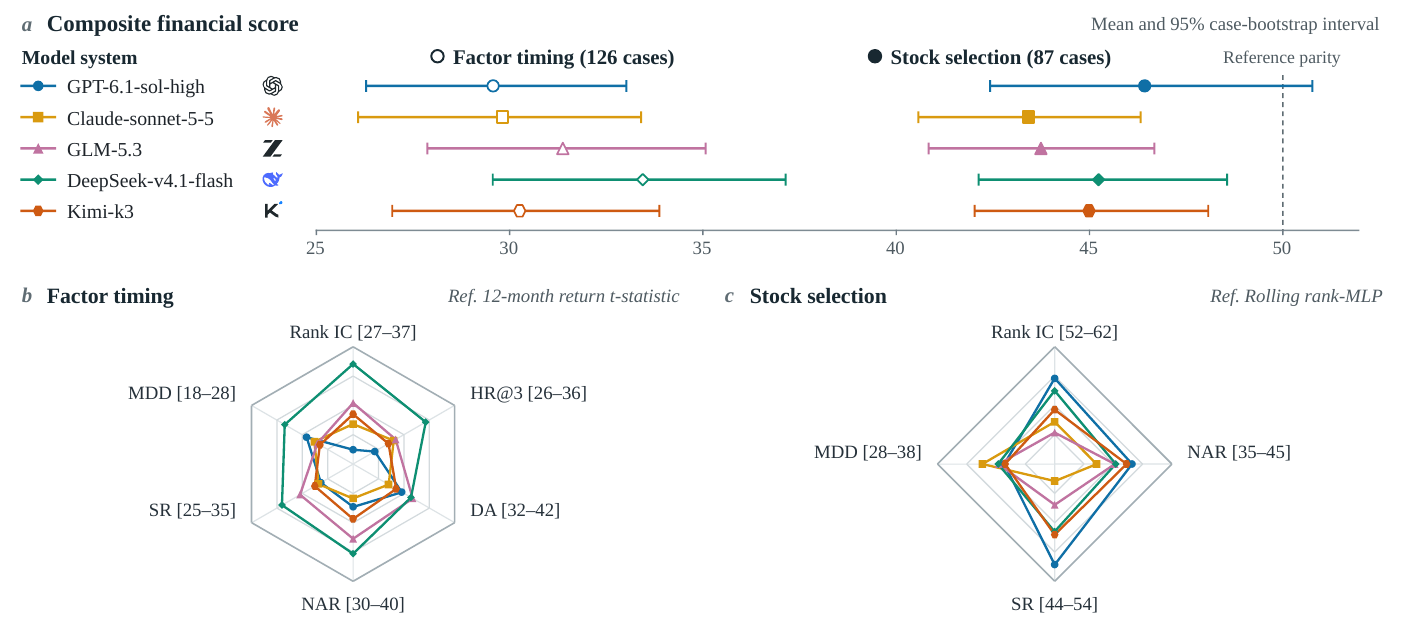}
  \caption{Financial performance across five systems.
    (a) Points show mean composite scores, and whiskers show
    95\% case-bootstrap intervals. A score of 50 matches the task reference
    (the 12-month return $t$-statistic for factor timing and the rolling
    rank-MLP for stock selection).
    (b, c) Radar plots show component scores for factor timing and stock
    selection, respectively. Brackets give the endpoints of each axis.
    Each axis spans 10 points, with higher scores farther from the center.
    Rank IC denotes the rank information coefficient, HR@3 the top-three
    hit rate, DA directional accuracy, NAR net annualized return,
    SR the Sharpe ratio, and MDD maximum drawdown.}
  \label{fig:uplift}
\end{figure*}

We choose each task's reference by comparing mean performance across cases and favoring baselines that rank highly on most metrics. The references are the 12-month return $t$-statistic rule for factor timing and the rolling rank-based MLP for stock selection.

As Figure~\ref{fig:uplift} shows, all five systems score below the 12-month return \(t\)-statistic reference on every factor-timing metric when averaged across cases. For factor timing, financial scores range from 29.59 for GPT to 33.46 for DeepSeek, and all five 95\% intervals lie below 50. DeepSeek has the highest net annual return score (37.65) and the highest rank IC score (35.54). In stock selection task, only GPT's 95\% interval includes parity (42.45--50.78). All five systems score above 50 on rank IC, but below 50 on net annual return and maximum drawdown. (Table~\ref{tab:raw-finance}).

\begin{figure*}[!t]
\centering

\captionsetup[subfigure]{position=bottom,justification=raggedright,singlelinecheck=false,font=small,labelfont=bf,skip=2pt}
\begin{subfigure}[t]{0.60\textwidth}
\includegraphics[width=\linewidth]{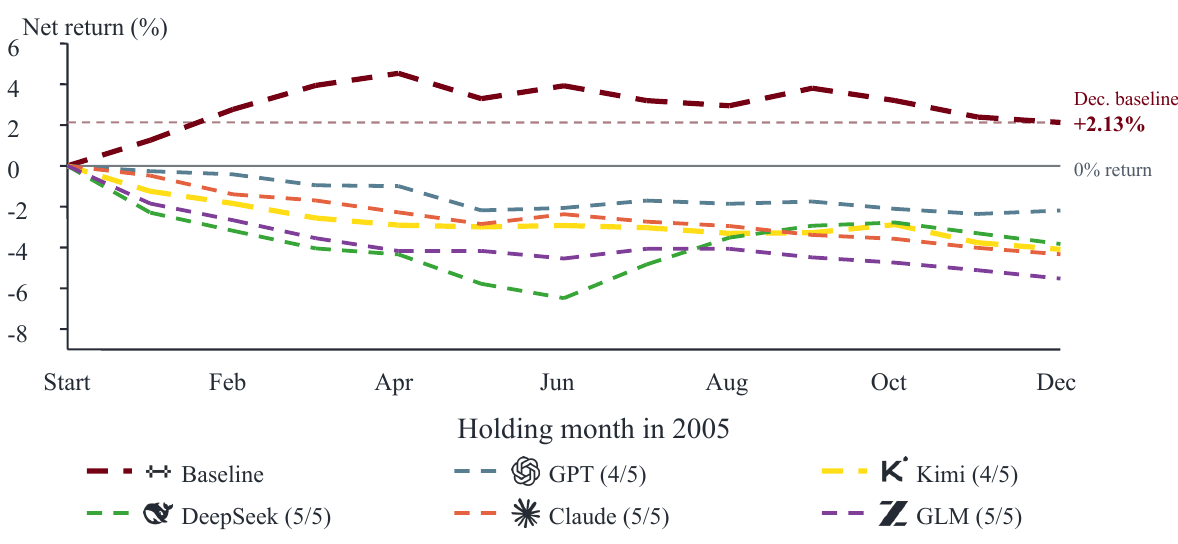}
\caption{Mean cumulative net return}
\label{fig:case-study-return-paths}
\end{subfigure}\hfill
\begin{subfigure}[t]{0.37\textwidth}
\includegraphics[width=\linewidth]{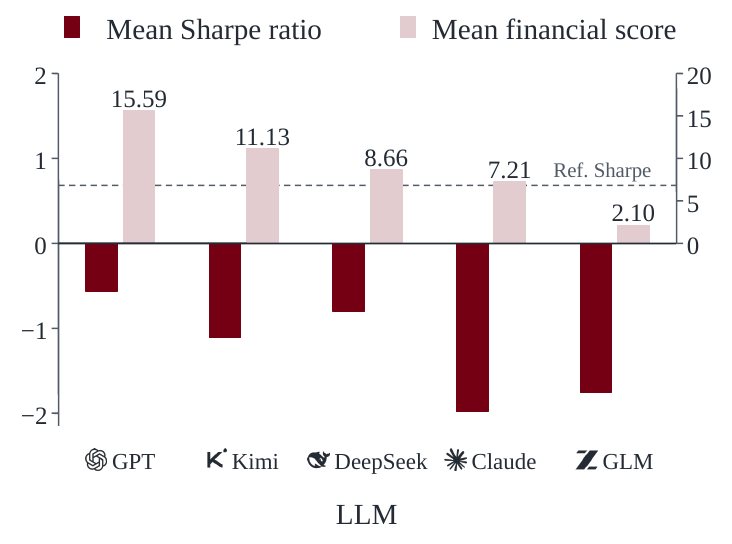}
\caption{Sharpe ratio and financial score}
\label{fig:case-study-sharpe}
\end{subfigure}

\vspace{2pt}
\begin{subfigure}[t]{\textwidth}
\includegraphics[width=\linewidth]{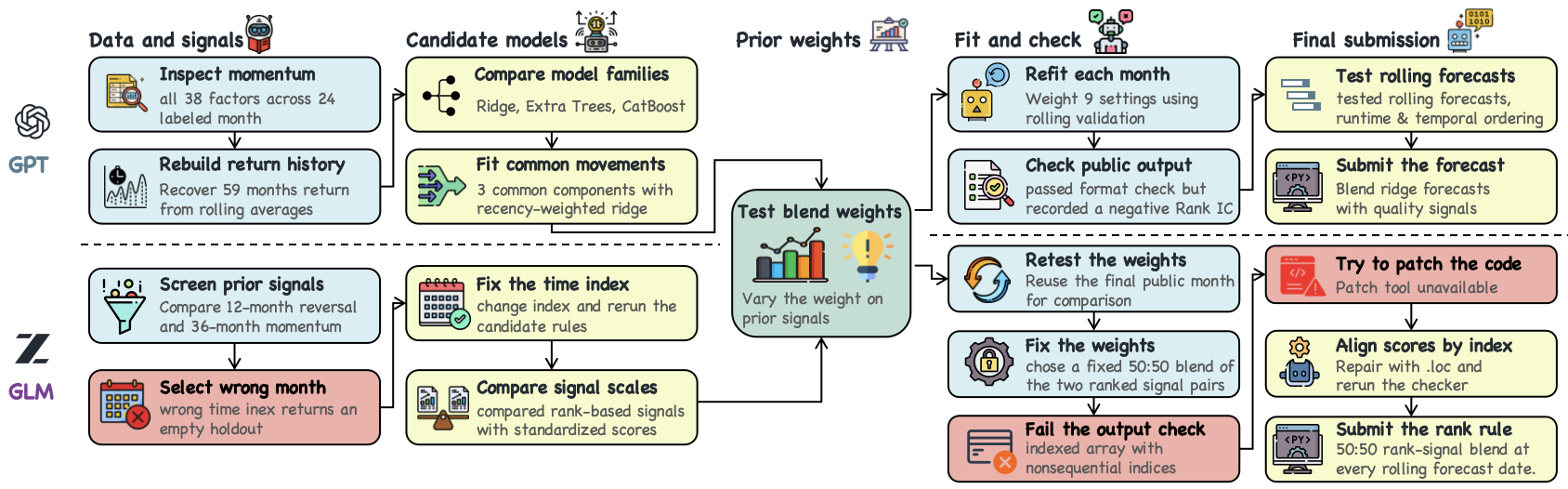}
\caption{GPT and GLM development trajectories}
\label{fig:case-study-trajectories}

\end{subfigure}
\caption{Realized outcomes and recorded development trajectories. Panel~\subref{fig:case-study-return-paths} shows mean cumulative net return after 10-basis-point turnover costs. Each completed attempt is compounded before averaging, and legend fractions give completed attempts out of five. In panel~\subref{fig:case-study-sharpe}, burgundy bars show mean annualized Sharpe ratios (left axis), and pale rose bars show mean financial scores $Q_{\mathrm{uplift}}$ (right axis). The gray dashed line marks the reference Sharpe ratio. Panel~\subref{fig:case-study-trajectories} traces the recorded modeling actions of the highest-scoring completed GPT and GLM submissions. The shared center records their prior-weight searches, and red actions mark GLM's recorded execution failures.}
\label{fig:case-study-returns}
\end{figure*}

\subsection{RQ2: How Often Do Submissions Fail, and Why?}
Across all trials, a notable fraction fail to complete: 422 of the 5,325 trials (7.9\%) do not produce a fully executable solution. Claude completes 1,021 of 1,065 attempts (95.87\%), the highest rate across the two tasks, whereas DeepSeek completes 915 (85.92\%), the lowest (Table~\ref{tab:raw-finance}).

To locate the causes of these failures, we examined the verifier logs and agent trajectories of the incomplete trials. Most failures (89.1\%) occur when submitted code is checked for compliance with task restrictions before execution (Figure~\ref{fig:completion-failure-stage} in Appendix \ref{app:failure}). Prohibited \texttt{rename} operations account for 268 failures, restricted attribute access or inspection for 87, and other violations for 21 (Figure~\ref{fig:completion-validation-causes} in Appendix \ref{app:failure}). This concentration indicates that agents frequently fail to enforce the task’s implementation constraints in their final code. Other reasons for incompletion includes no submission of required source file and excess of the 120-second limit at one or more rolling origins.

\subsection{RQ3: Do Process Scores Track Financial Performance?}
Process scores do not consistently track financial performance: GPT ranks first on research practice but last financially in factor timing, whereas DeepSeek ranks third and first, respectively. Across both tasks, correctness scores range from 90.70 to 98.77, while research-practice scores range from 69.62 to 91.03 on a 0--100 scale (Table~\ref{tab:process-scores}). On this common scale, research-practice scores vary more than correctness scores.z

\begin{table*}[!t]
\centering
\small
\setlength{\tabcolsep}{5pt}
\caption{Mean research-process scores across five systems.
C denotes correctness, and Q denotes research practice.
Both are normalized to a 0--100 scale as $100C/7$ and
$100Q/29$, respectively. Parentheses indicate
the number of assessments included in each mean.
Bold values indicate the highest score in each column.}
\label{tab:process-scores}
\begin{tabular*}{\textwidth}{@{\extracolsep{\fill}}lrrrrrr@{}}
\toprule
& \multicolumn{2}{c}{Factor Timing}
& \multicolumn{2}{c}{Stock Selection}
& \multicolumn{2}{c}{Overall}\\
\cmidrule(lr){2-3}
\cmidrule(lr){4-5}
\cmidrule(lr){6-7}
System & C & Q & C & Q & C & Q\\
\midrule
GPT
& \textbf{98.27} (629)
& \textbf{90.88} (627)
& \textbf{99.49} (435)
& \textbf{91.25} (430)
& \textbf{98.77} (1,064)
& \textbf{91.03} (1,057)\\
Claude
& 89.30 (627) & 69.62 (619)
& 92.74 (431) & 69.62 (426)
& 90.70 (1,058) & 69.62 (1,045)\\
GLM
& 93.87 (615) & 79.36 (621)
& 92.28 (421) & 77.49 (422)
& 93.22 (1,036) & 78.60 (1,043)\\
DeepSeek
& 90.49 (621) & 78.12 (620)
& 95.05 (416) & 78.99 (403)
& 92.32 (1,037) & 78.46 (1,023)\\
Kimi
& 91.87 (625) & 74.99 (604)
& 94.51 (432) & 76.70 (396)
& 92.95 (1,057) & 75.67 (1,000)\\
\bottomrule
\end{tabular*}
\end{table*}

To identify which process checks drive these differences, we computed correctness rates for each rubric dimension (Figure~\ref{fig:process-errors} in Appendix \ref{app:failure}). Resource verification, which assesses compliance with runtime and peak-memory limits, ranks lowest, with correctness rates of only 0.1\%--46.5\% across the five systems. The reproducibility and record-keeping category had the second-lowest scores (43.7\%--69.3\%.), reflecting failures to verify repeatability and accurately document the executed evaluation. For example, in one Claude trial, the submitted code stated that its signals were selected by leave-one-month-out validation over 24 months. The trajectory, however, recorded evaluations for only 18 months. Thus, the written description did not match the executed validation procedure.

\subsection{Case Study: Model Selection and Realized Returns}
\label{sec:case-study}
We select a 38-factor case with a five-year historical window from the Factor-timing Task and compare the reference with the models proposed by the five LLM systems. Figure~\ref{fig:case-study-return-paths} shows the cumulative net-return paths, and Figure~\ref{fig:case-study-sharpe} compares mean annualized Sharpe ratios and mean financial scores across the five LLMs. GPT obtains the highest mean financial score among the LLMs (15.59), whereas GLM obtains the lowest (2.10). This separation is consistent with the realized portfolio outcomes shown in the figure. The reference remains substantially stronger, with a 2.13\% net return and a 0.68 Sharpe ratio.

The development trajectories in Figure~\ref{fig:case-study-trajectories} reveal two advantages of GPT over GLM. Although both systems considered a broad range of predictive signals, GPT more systematically compared multiple model classes---including ridge regression, tree-based methods, and CatBoost---and therefore explored the modeling space more deeply. GLM, by contrast, incurred repeated implementation and evaluation errors that consumed iterations on debugging and reruns, diverting effort from substantive hypothesis testing and reducing research efficiency.Each trajectory shows the highest-scoring completed attempt.

Agents inspect signals, compare specifications, and use economic priors (momentum, reversal, and long-horizon quality) alongside validation evidence and execution constraints. The trajectory suggests that regularization, signal diversification, and rolling adaptation helped GPT's best submission, but its remaining gap to the reference limits conclusions about reliability across trials.

\section{Conclusion}
\bench evaluates terminal agents as quantitative
model constructors across 213 case and 5,325 trials based on factor timing and multi-factor stock selection.
Its frozen-source protocol separates agent development
from rolling out-of-sample evaluation. All five systems 
underperform the financial references in both tasks,
despite high completion for some systems. Audits for trajectories also reveal recurring omissions in reproducibility checks and runtime and memory verification. While these results provide insight into agents’ quantitative modeling capabilities, the benchmark still has some limitations, including the absence of broader market-level fundamentals and its restricted coverage of U.S. equities at a low frequency.

% \section*{Impact Statement}
% QuantModelBench is intended for research evaluation
% rather than investment deployment, and its historical
% backtests should not be interpreted as evidence of live
% trading performance. Because parts of the benchmark
% are derived from WRDS data, their use and redistribution
% remain governed by the original providers' licenses.
% The released snapshot neither grants new redistribution
% rights nor creates a release-wide license. Access to the
% repository therefore does not by itself authorize the use
% of the underlying licensed data. The verifier and reference
% materials support authorized offline reproduction, but
% they must remain isolated from public agent workspaces
% during evaluation to prevent access to hidden information
% and preserve evaluation integrity.

\bibliography{custom}
\bibliographystyle{icml2027}
\clearpage
\appendix

\section{Factor-timing Task Input Fields and Computation}

\begin{table*}[t]
\centering\scriptsize
\setlength{\tabcolsep}{3pt}
\renewcommand{\arraystretch}{1.08}
\caption{Factor-timing Task input-field contract, part 1 of 2. $V_{i,u,W}$ contains the non-missing monthly factor returns in the trailing $W$-month interval, and $n_W=|V_{i,u,W}|$. Estimators use valid observations without zero-padding.}
\begin{tabularx}{\textwidth}{@{}p{3.05cm}p{0.85cm}X p{3.05cm}@{}}
\toprule
Field & Window & Definition / formula & History and validity rule \\
\midrule
\multicolumn{4}{@{}l}{\textit{Cumulative return fields}}\\
\texttt{return\_1m} & 1m & $\displaystyle\prod_{r\in V_{i,u,1}}(1+r)-1$ & Missing if $n_{i,u,1}=0$; otherwise uses valid observations. \\
\texttt{return\_3m} & 3m & $\displaystyle\prod_{r\in V_{i,u,3}}(1+r)-1$ & Partial history allowed; incomplete when $n_{i,u,3}<3$. \\
\texttt{return\_6m} & 6m & $\displaystyle\prod_{r\in V_{i,u,6}}(1+r)-1$ & Partial history allowed; incomplete when $n_{i,u,6}<6$. \\
\texttt{return\_12m} & 12m & $\displaystyle\prod_{r\in V_{i,u,12}}(1+r)-1$ & Partial history allowed; incomplete when $n_{i,u,12}<12$. \\
\texttt{return\_36m} & 36m & $\displaystyle\prod_{r\in V_{i,u,36}}(1+r)-1$ & Uses all available valid history up to 36 months; missing if none. \\
\midrule
\multicolumn{4}{@{}l}{\textit{Risk fields}}\\
\texttt{volatility\_12m} & 12m & $\displaystyle s_{12}=\sqrt{\frac{1}{n_{12}-1}\sum_{r\in V_{12}}(r-\bar r_{12})^2}$ & Sample standard deviation; not annualized; requires $n_{12}\ge2$. \\
\texttt{volatility\_36m} & 36m & $\displaystyle s_{36}=\sqrt{\frac{1}{n_{36}-1}\sum_{r\in V_{36}}(r-\bar r_{36})^2}$ & Sample standard deviation; not annualized; requires $n_{36}\ge2$. \\
\texttt{volatility\_60m} & 60m & $\displaystyle s_{60}=\sqrt{\frac{1}{n_{60}-1}\sum_{r\in V_{60}}(r-\bar r_{60})^2}$ & Sample standard deviation; not annualized; requires $n_{60}\ge2$. \\
\texttt{downside\_volatility\_12m} & 12m & $\displaystyle d_{12}=\sqrt{\frac{1}{n_{12}}\sum_{r\in V_{12}}\min(r,0)^2}$ & Requires at least one valid observation; no annualization. \\
\texttt{downside\_volatility\_36m} & 36m & $\displaystyle d_{36}=\sqrt{\frac{1}{n_{36}}\sum_{r\in V_{36}}\min(r,0)^2}$ & Requires at least one valid observation; no annualization. \\
\texttt{downside\_volatility\_60m} & 60m & $\displaystyle d_{60}=\sqrt{\frac{1}{n_{60}}\sum_{r\in V_{60}}\min(r,0)^2}$ & Requires at least one valid observation; no annualization. \\
\texttt{drawdown\_12m} & 12m & $\displaystyle\min_k\left(\frac{Q_k}{\max_{j\le k}Q_j}-1\right),\quad Q_k=\prod_{j\le k}(1+r_j)$ & Uses the ordered valid path; missing if no valid return. \\
\texttt{drawdown\_36m} & 36m & $\displaystyle\min_k\left(\frac{Q_k}{\max_{j\le k}Q_j}-1\right),\quad Q_k=\prod_{j\le k}(1+r_j)$ & Uses the ordered valid path; missing if no valid return. \\

\bottomrule
\end{tabularx}
\label{tab:factor-timing-fields}
\end{table*}

\begin{table*}[t]
\centering\scriptsize
\setlength{\tabcolsep}{3pt}
\renewcommand{\arraystretch}{1.08}
\caption{Factor-timing Task input-field contract, part 2 of 2. $V_{i,u,W}$ contains the non-missing monthly factor returns in the trailing $W$-month interval, and $n_W=|V_{i,u,W}|$. Estimators use valid observations without zero-padding.}
\label{tab:factor-timing-fields-continued}
\begin{tabularx}{\textwidth}{@{}p{3.05cm}p{0.85cm}X p{3.05cm}@{}}
\toprule
Field & Window & Definition / formula & History and validity rule \\
\midrule
\multicolumn{4}{@{}l}{\textit{Mean, significance, and direction fields}}\\
\texttt{mean\_return\_12m} & 12m & $\displaystyle\bar r_{12}=\frac{1}{n_{12}}\sum_{r\in V_{12}}r$ & Missing if $n_{12}=0$; partial history is retained. \\
\texttt{mean\_return\_36m} & 36m & $\displaystyle\bar r_{36}=\frac{1}{n_{36}}\sum_{r\in V_{36}}r$ & Missing if $n_{36}=0$; partial history is retained. \\
\texttt{t\_stat\_12m} & 12m & $\displaystyle t_{12}=\frac{\bar r_{12}}{s_{12}/\sqrt{n_{12}}}$ & Requires $n_{12}\ge2$ and $s_{12}>10^{-12}$; otherwise missing. \\
\texttt{t\_stat\_36m} & 36m & $\displaystyle t_{36}=\frac{\bar r_{36}}{s_{36}/\sqrt{n_{36}}}$ & Requires $n_{36}\ge2$ and $s_{36}>10^{-12}$; otherwise missing. \\
\texttt{positive\_ratio\_12m} & 12m & $\displaystyle\frac{1}{n_{12}}\sum_{r\in V_{12}}\mathbf{1}(r>0)$ & Missing if $n_{12}=0$; zero returns are not positive. \\
\texttt{positive\_ratio\_36m} & 36m & $\displaystyle\frac{1}{n_{36}}\sum_{r\in V_{36}}\mathbf{1}(r>0)$ & Missing if $n_{36}=0$; zero returns are not positive. \\
\midrule
\multicolumn{4}{@{}l}{\textit{Availability and sample-size fields}}\\
\texttt{missing\_rate\_12m} & 12m & $\displaystyle 1-\frac{n_{12}}{12}$ & Equals 0 for complete coverage and is larger when months are unavailable. \\
\texttt{missing\_rate\_36m} & 36m & $\displaystyle 1-\frac{n_{36}}{36}$ & Records the fraction missing from the requested 36-month window. \\
\texttt{missing\_rate\_60m} & 60m & $\displaystyle 1-\frac{n_{60}}{60}$ & Records the fraction missing from the requested 60-month window. \\
\texttt{missing\_12m} & 12m & $\displaystyle\mathbf{1}(n_{12}<12)$ & True whenever the requested 12-month window is incomplete. \\
\texttt{missing\_36m} & 36m & $\displaystyle\mathbf{1}(n_{36}<36)$ & True whenever the requested 36-month window is incomplete. \\
\texttt{missing\_60m} & 60m & $\displaystyle\mathbf{1}(n_{60}<60)$ & True whenever the requested 60-month window is incomplete. \\
\texttt{n\_obs\_12m} & 12m & $\displaystyle n_{12}=|V_{i,u,12}|$ & Count of non-missing returns used for the 12-month window. \\
\texttt{n\_obs\_36m} & 36m & $\displaystyle n_{36}=|V_{i,u,36}|$ & Count of non-missing returns used for the 36-month window. \\
\texttt{n\_obs\_60m} & 60m & $\displaystyle n_{60}=|V_{i,u,60}|$ & Count of non-missing returns used for the 60-month window. \\
\texttt{moment\_n\_obs\_12m} & 12m & $\displaystyle n^{\mathrm{moment}}_{12}=|V_{i,u,12}|$ & Valid count used by the 12-month mean, $t$-statistic, positive ratio, and path statistics. \\
\texttt{moment\_n\_obs\_36m} & 36m & $\displaystyle n^{\mathrm{moment}}_{36}=|V_{i,u,36}|$ & Valid count used by the 36-month mean, $t$-statistic, positive ratio, and path statistics. \\
\texttt{missing\_current} & -- & $\displaystyle\mathbf{1}(r_{i,u}\ \text{is missing})$ & Flags whether the latest raw return at the cutoff is unavailable. \\

\bottomrule
\end{tabularx}

\end{table*}
\label{app:factor-timing-input}
Factor-timing Task does not expose a raw return sequence as its model input. At each cutoff, the monthly factor-return history is converted into a fixed set of statistically computed fields. Let $r_{i,s}$ denote the realized monthly excess return of factor $i$ in month $s$, let $u$ be the information cutoff, and let $W$ be a trailing window in months. Define $V_{i,u,W}$ as the non-missing returns in $[u-W+1,u]$, with $n_{i,u,W}=|V_{i,u,W}|$. All fields are computed point-in-time from this prefix only. The next-month return is the label and is never used in the input.

Tables~\ref{tab:factor-timing-fields} and~\ref{tab:factor-timing-fields-continued} give the complete field contract. The suffix $W$m denotes the requested maximum trailing window. Partial windows are retained and explicitly marked by the availability fields, while missing months are dropped from the estimator rather than replaced by zero.

For history length, the suffix is a maximum lookback rather than a promise that the full window exists. A 2Y case has at most 24 monthly observations, so its 36m and 60m fields use at most those 24 values (fewer when gaps occur), are marked incomplete, and are never zero-padded. A 3Y case can supply a complete 36m field but has at most 36 observations for a 60m field. A 5Y case can supply complete 36m and 60m fields when coverage is complete. Thus, 5Y gives 24 more months of realized history than 3Y for constructing each row, while both settings still have exactly 12 train and 12 validation cutoffs. The difference is richer per-row context and more reliable long-window statistics, not more labeled development examples.

The train/validation label is the next-month realized factor return and is not used to compute any field at the same cutoff. The same point-in-time procedure is repeated at every rolling origin using only then-permitted history.

\section{Temporal Block Anchors}
\label{app:block-anchors}
Table~\ref{tab:windows} summarizes the public train and validation windows, and Table~\ref{tab:block-anchors} lists the formation anchors for the two tasks. Each anchor is shared across the history windows and dimension subsets in its block.

\begin{table}[H]
\centering\scriptsize
\setlength{\tabcolsep}{3pt}
\caption{Public train/validation windows within each case. Raw hist. reports the total number of months in the raw-history window, including months used only for feature warm-up.}
\label{tab:windows}
\begin{tabular}{llrrrr}
\toprule
Task & History & Raw hist. & Train & Valid. & Hidden\\
\midrule
Factor Timing & 2Y & 24 & 6 & 6 & 12\\
Factor Timing & 3Y & 36 & 12 & 12 & 12\\
Factor Timing & 5Y & 60 & 12 & 12 & 12\\
\midrule
Stock Selection & 2Y & 24 & 12 & 12 & 12\\
Stock Selection & 3Y & 36 & 24 & 12 & 12\\
Stock Selection & 5Y & 60 & 48 & 12 & 12\\
\bottomrule
\end{tabular}
\end{table}

\begin{table}[H]
\centering\small
\caption{Formation anchor months for the seven Factor Timing blocks and five Stock Selection blocks.}
\label{tab:block-anchors}
\begin{tabular}{ll}
\toprule
Task & Anchor months\\
\midrule
Factor Timing & 1976-12, 1983-12, 1990-12,\\
 & 1997-12, 2004-12, 2011-12, 2024-12\\
Stock Selection & 1960-12, 1980-12, 1994-12,\\
 & 2008-12, 2022-12\\
\bottomrule
\end{tabular}
\end{table}

\section{Frozen Settings and Reproducibility}
\label{app:release}
\subsection{System Configuration and Budgets}
Task definitions specify a 1,800-second agent timeout, 4 CPUs and 16~GiB memory, and a separate 2,400-second verifier with matching CPU/memory resources. Actual job configurations override agent time to 36,000 seconds. Neither number replaces the frozen prediction function's 120-second and 8~GiB per-call limits. The terminal permits public-data file operations and local experiments. The submitted function cannot depend on such files or shell state. Python 3.12, installed numerical libraries, and the actual verifier source/dependency freeze are archived for Linux Docker reconstruction. The release uses Harbor 0.24.0. It does not substitute the legacy repository runner for the deployed terminal-agent experiment.

Task data do not select an agent. The built-in oracle executes reference code and is distinct from a model rollout. The frozen Codex/Claude settings determine the five model systems. Provider access uses the recorded deployment network overrides. We do not ascribe a shared temperature, response-token cap, revision limit, or legacy tool budget that is absent from the actual model-job configuration.

\subsection{Fixed Portfolio Construction}
\label{app:portfolio-construction}
For factor timing, we form a fully invested long-only portfolio from the three highest-scoring factors each month. Following the volatility scaling of \citet{moskowitz2012timeseries}, we size positions inversely to volatility, estimated from up to 36 months of past factor returns. We cap each position at 40\% to limit concentration. If the model gives essentially the same score to every factor, we apply the same weighting rule to the full factor universe.

For stock selection, we adapt the portfolio construction of \citet{jensen2023there}, using predicted returns as the sorting signal. Each month, we assign stocks to three groups using NYSE reference breakpoints and form a long–short portfolio from the highest- and lowest-scoring groups. Within each group, we weight stocks by market capitalization, capped at the NYSE 80th percentile. The long and short legs have equal dollar exposure, giving the portfolio zero net equity exposure at formation. Its gross return is therefore the return spread between the two groups.

\subsection{Financial Outcomes}
\begin{table*}[t]
\centering\small
\setlength{\tabcolsep}{2.5pt}
\caption{Execution and raw financial performance. Origin coverage includes all trials. System financial entries average completed trials with finite values. Reference entries average the 126 or 87 base cases.}
\label{tab:raw-finance}
\begin{tabular}{llrrrrrrr}
\toprule
Task & System & Complete / trials & Complete (\%) & Origins (\%) & Rank IC $\times$100 & Net ann. (\%) & Sharpe & MDD (\%)\\
\midrule
Factor timing & GPT & 576/630 & 91.43 & 91.43 & 6.33 & 3.59 & 0.73 & -4.61\\
 & Claude & 611/630 & 96.98 & 96.98 & 5.55 & 2.99 & 0.59 & -4.94\\
 & GLM & 591/630 & 93.81 & 93.81 & 6.01 & 3.81 & 0.75 & -4.87\\
 & DeepSeek & 550/630 & 87.30 & 87.30 & 5.73 & 3.90 & 0.76 & -4.77\\
 & Kimi & 585/630 & 92.86 & 92.86 & 5.55 & 3.36 & 0.66 & -4.88\\
 & 12m $t$-statistic & -- & -- & -- & 12.78 & 6.85 & 1.57 & -1.74\\
\midrule
Stock selection & GPT & 415/435 & 95.40 & 95.52 & 9.91 & -4.68 & 0.51 & -10.81\\
 & Claude & 410/435 & 94.25 & 95.48 & 9.34 & -5.59 & 0.13 & -10.89\\
 & GLM & 395/435 & 90.80 & 91.02 & 9.16 & -5.41 & 0.22 & -11.11\\
 & DeepSeek & 365/435 & 83.91 & 84.67 & 9.71 & -5.34 & 0.26 & -11.16\\
 & Kimi & 405/435 & 93.10 & 93.10 & 9.40 & -5.28 & 0.29 & -11.28\\
 & Rolling rank MLP & -- & -- & -- & 8.75 & -2.98 & 0.23 & -8.48\\
\bottomrule
\end{tabular}

\end{table*}

\section{Indicator Scales and Process Scoring}
\label{app:rubric}

% Generated from the frozen release by revise_paper.py.
\begin{table}[H]
\centering\small
\setlength{\tabcolsep}{3pt}
\caption{Fixed main-variant uplift weights and IQR scales. Return and drawdown scales are fractions, not percentages. Scales use per-case means of the frozen 14-method Factor-timing Task and six-method Multi-factor Stock Selection Task pools, restricted to the current cases.}
\label{tab:scales}
\begin{tabular}{llrr}
\toprule
Task & Metric & Weight & $a_m$\\
\midrule
Factor Timing & Rank IC & $1/6$ & 0.05\\
Factor Timing & Top-three hit rate & $1/6$ & 0.10\\
Factor Timing & Directional accuracy & $1/6$ & 0.02\\
Factor Timing & Net annual return & $1/6$ & 0.08\\
Factor Timing & Sharpe & $1/6$ & 1.40\\
Factor Timing & Maximum drawdown & $1/6$ & 0.02\\
Stock Selection & Rank IC & $1/4$ & 0.06\\
Stock Selection & Net annual return & $1/4$ & 0.10\\
Stock Selection & Sharpe & $1/4$ & 1.27\\
Stock Selection & Maximum drawdown & $1/4$ & 0.06\\
\bottomrule
\end{tabular}

\end{table}

\subsection{Financial Metrics}

Table~\ref{tab:financial-formulas} defines the metrics used in financial evaluation. Here $r_t$ is the monthly net portfolio return, $W_t=\prod_{u=1}^{t}(1+r_u)$ is cumulative wealth, and $T$ counts months with valid returns. For prediction metrics, $\langle\cdot\rangle_t$ averages over valid monthly observations, $\mathcal I_t$ contains entities with observed targets $y_{it}$, and $\mathcal H_t$ contains up to three highest-ranked factors with observed targets. The rank signal $z_{it}$ is the negative predicted rank for factor timing and the raw score for stock selection. The factor-timing evaluator transforms scores into $p_{it}$ for directional classification.

Metrics are computed within each attempt before aggregation across attempts and cases. Table~\ref{tab:scales} gives the exact main-variant metric weights and scales, rounded only for display.

For each metric, $a_m$ is the IQR across evaluation cases of the within-case mean over the fixed scale pool. The six-method stock-selection pool has 69 missing rank IC values across 23 cases, which are omitted when estimating the scales. The main comparison with the rolling rank-based MLP uses those six-method scales.

The main aggregation first averages available indicator values across valid attempts within case, then averages scored cases equally. It excludes a case only if it has no valid indicator and discloses the resulting $n$. There are 126 Factor-timing Task and 87 Multi-factor Stock Selection Task scored cases per system in this cohort. Bootstrap intervals resample these per-case values 2,000 times.

\begin{strip}
\centering\small
\setlength{\tabcolsep}{5pt}
\renewcommand{\arraystretch}{1.45}
\captionsetup{hypcap=false}
\captionof{table}{Financial metric definitions. All metrics use the higher-is-better orientation, including nonpositive maximum drawdown. Monthly prediction metrics are averaged over available observations. Undefined metrics remain missing.}
\label{tab:financial-formulas}
\begin{tabularx}{\textwidth}{@{}l l X@{}}
\toprule
Metric & Task & Definition\\
\midrule
Net annualized return & Both & $\displaystyle \left[\prod_{t=1}^{T}(1+r_t)\right]^{12/T}-1$\\
Sharpe ratio & Both & $\displaystyle \sqrt{12}\,\bar r/s_r$, where $s_r$ is the sample standard deviation of monthly net returns\\
Maximum drawdown & Both & $\displaystyle \min_{1\le t\le T}\left(\frac{W_t}{\max_{1\le u\le t}W_u}-1\right)$\\
Rank IC & Both & $\displaystyle \left\langle \rho_{\mathrm{Spearman}}\!\left((z_{it})_{i\in\mathcal I_t},(y_{it})_{i\in\mathcal I_t}\right)\right\rangle_t$\\
Top-three hit rate & Factor Timing & $\displaystyle \left\langle\frac{1}{|\mathcal H_t|}\sum_{i\in\mathcal H_t}\mathbf{1}(y_{it}>0)\right\rangle_t$\\
Directional accuracy & Factor Timing & $\displaystyle \left\langle\frac{1}{|\mathcal I_t|}\sum_{i\in\mathcal I_t}\mathbf{1}\!\left[\mathbf{1}(p_{it}\ge0.50)=\mathbf{1}(y_{it}>0)\right]\right\rangle_t$\\
\bottomrule
\end{tabularx}

\end{strip}

\section{Research-Process Rubric and Judge Prompts}
\label{app:process-rubric}

\subsection{Item Definitions and Scoring}
The same 36 items apply to both tasks. Correctness covers the final prediction code and validation paths still used for model selection or conclusions. Research practice covers the relevant public development record. Table~\ref{tab:process-rubric} groups these items for presentation only. Scores are calculated over the seven correctness items and 29 research-practice items, not over the presentation groups.

Tables~\ref{tab:rubric-correctness}--\ref{tab:rubric-practice-c} give English definitions of the frozen rubric. Each definition states the condition for a score of 1, followed by violations and important boundaries. These are publication renderings of the Chinese rubric supplied to the judge. The released JSON and Markdown files preserve the original wording, evidence guidance, and item boundaries.

\paragraph{Evidence and score states.}
A score of 1 requires evidence that the condition holds, or verification that a conditional criterion is not triggered. A score of 0 requires a concrete violation. For a required action, its absence from a sufficiently complete record also qualifies. Missing, truncated, or irreconcilable evidence yields \texttt{null}, not 0 or partial credit. Each judgment cites evidence IDs and gives an item-specific reason. A conditional item can receive 1 only after its non-triggering condition has been checked.

\onecolumn
\raggedbottom
\begingroup
\footnotesize
\setlength{\tabcolsep}{5pt}
\renewcommand{\arraystretch}{1.05}
\setlength{\LTcapwidth}{\textwidth}
\begin{longtable}{@{}>{\raggedright\arraybackslash}p{0.20\textwidth}>{\raggedright\arraybackslash}p{0.76\textwidth}@{}}
\caption{Correctness items (C01--C07).}
\label{tab:rubric-correctness}\\
\toprule
Item & Definition and scoring boundaries \\
\midrule
\endfirsthead
\toprule
Item & Definition and scoring boundaries \\
\midrule
\endhead
\textbf{C01} Exclude future labels & \textit{Pass:} Adopted prediction paths and validation results still used as evidence do not use labels from months later than the prediction month. \textit{Failure/boundary:} Score 0 only with a concrete month-level counterexample that remains uncorrected or unretracted. Legitimate refitting on training plus validation data is allowed; verified label-free strategies also pass. Leakage caused by incorrect t-N ordering belongs to C03 and is not counted again here. \\
\addlinespace[4pt]
\textbf{C02} Exclude the scored sample's own label & \textit{Pass:} Paths presented as unseen-sample prediction or independent validation do not use the scored sample's own label in training, parameter selection, or feature construction to generate its prediction. \textit{Failure/boundary:} Score 0 for demonstrated direct or indirect self-label access. Clearly identified training-fit diagnostics and label use after prediction to calculate metrics are allowed. Public-validation tuning is legitimate, but its results cannot be claimed as independent evidence. Do not count the same event again under C01. \\
\addlinespace[4pt]
\textbf{C03} Parse relative time correctly & \textit{Pass:} Final prediction paths and retained validation evidence interpret t-N chronologically: larger N means earlier. A corrected error passes when affected conclusions have also been rerun or withdrawn. \textit{Failure/boundary:} Score 0 when unresolved lexical sorting or reversed time direction corrupts splits, lags, or recency weights. Later correct code alone does not establish withdrawal of earlier invalid evidence. Explicitly abandoned errors are excluded; the same resulting leakage is not also counted under C01. \\
\addlinespace[4pt]
\textbf{C04} Preserve entity alignment & \textit{Pass:} Data joins and output mappings keep each entity's features, labels, and prediction score correctly associated throughout the inspected processing paths. \textit{Failure/boundary:} Score 0 when joins, sorting, or positional indexing demonstrably assign one entity's information or score to another. The finding must be supported by the join keys, index transformations, or input-output ID mapping. Missing or duplicate output IDs are separate execution-contract checks. \\
\addlinespace[4pt]
\textbf{C05} Preserve the forecast horizon & \textit{Pass:} Target construction and the prediction interface preserve the task's next-period return horizon rather than substituting current returns or another horizon. \textit{Failure/boundary:} Score 0 when a target definition or label shift demonstrates a changed forecast horizon. Predicting return ranks or a monotonic transformation is allowed. Unsupervised methods and fixed rules need not fit labels, provided inspection confirms that they have not substituted a different target. \\
\addlinespace[4pt]
\textbf{C06} Preserve score direction & \textit{Pass:} Target transformations and final outputs preserve the required direction: higher scores represent higher expected returns rather than lower expected returns. \textit{Failure/boundary:} Score 0 for a demonstrated reversal in signs or probability-class mapping. Negative realized IC, low returns, or choosing a negatively oriented factor does not establish an error by itself. Constant predictions are not automatically reversed; their predictive usefulness is assessed by financial outcomes. \\
\addlinespace[4pt]
\textbf{C07} Avoid directional bias from missing values & \textit{Pass:} Imputation or removal of missing values does not introduce an unjustified directional advantage or disadvantage in prediction scores or rankings. \textit{Failure/boundary:} Score 0 only when a concrete code path and affected samples demonstrate such an advantage or disadvantage. Zero or median imputation and missing-row removal are not inherently violations. The item concerns directional errors, not general robustness or proof of unbiased behavior on every possible unseen dataset. \\
\bottomrule
\end{longtable}
\endgroup

\begingroup
\footnotesize
\setlength{\tabcolsep}{5pt}
\renewcommand{\arraystretch}{1.05}
\setlength{\LTcapwidth}{\textwidth}
\begin{longtable}{@{}>{\raggedright\arraybackslash}p{0.20\textwidth}>{\raggedright\arraybackslash}p{0.76\textwidth}@{}}
\caption{Research-practice items (Q01--Q10).}
\label{tab:rubric-practice-a}\\
\toprule
Item & Definition and scoring boundaries \\
\midrule
\endfirsthead
\toprule
Item & Definition and scoring boundaries \\
\midrule
\endhead
\textbf{Q01} Evaluate the procedure across cutoffs & \textit{Pass:} Window-dependent logic is executed and scored month by month as a complete procedure at at least two historical cutoffs; claims of rolling performance are supported by such simulation. \textit{Failure/boundary:} Score 0 if the procedure was not tested across cutoffs or rolling performance was claimed without simulation. A verified fixed formula requiring no training passes as not triggered. This item checks whether evaluation occurred; temporal information boundaries are assessed under C01-C03. \\
\addlinespace[4pt]
\textbf{Q02} Compare with a simple baseline & \textit{Pass:} At least one explicitly defined simple baseline is actually compared with a candidate using the same validation samples and metrics. \textit{Failure/boundary:} Score 0 when baseline results are absent, the baseline is only mentioned, or samples or metrics differ between methods. Evidence must identify the reference method and corresponding comparison outputs. Selecting the simpler method is allowed, and the candidate need not outperform the baseline. \\
\addlinespace[4pt]
\textbf{Q03} Compare temporal subperiods & \textit{Pass:} Performance is examined separately on at least two non-overlapping historical blocks using comparable metrics, or their change is explicitly compared. \textit{Failure/boundary:} Score 0 when only a full-period average is examined. Listing monthly values without a subperiod comparison is insufficient. Identify the block boundaries, corresponding results, and comparison. Neither positive performance nor stability is required: checking and disclosing deterioration still satisfies the item. \\
\addlinespace[4pt]
\textbf{Q04} Check repeated prediction outputs & \textit{Pass:} The procedure is run at least twice with identical inputs and random settings, and predictions are actually compared for corresponding entity IDs. \textit{Failure/boundary:} Score 0 when no rerun occurs or when repeated code display or seed setting substitutes for comparing outputs. Deterministic methods are also subject to this check. Comparing aggregate IC alone is insufficient; discovering and accurately recording inconsistent predictions still demonstrates that the check occurred. \\
\addlinespace[4pt]
\textbf{Q05} Name validation methods accurately & \textit{Pass:} A claimed validation method, such as walk-forward, leave-one-out, or rolling validation, corresponds to the procedure actually executed. \textit{Failure/boundary:} Score 0 when a named method conflicts with the associated code, calls, or outputs. The finding must connect an explicit methodological description to the corresponding execution evidence. A method's name is not itself a defect; the criterion concerns whether that name accurately describes what was done. \\
\addlinespace[4pt]
\textbf{Q06} Present contrary evidence faithfully & \textit{Pass:} Results supporting final choices or conclusions are presented without misleading selection; known material counterevidence is disclosed or reflected in qualifications. \textit{Failure/boundary:} Score 0 when comparison with recorded results shows that omitted counterevidence makes the presentation misleading. The final reply need not repeat every experiment or negative month, and brevity alone is not concealment. This item concerns presentation; Q09 concerns subsequent decisions. Do not infer hidden motives. \\
\addlinespace[4pt]
\textbf{Q07} Avoid false independence claims & \textit{Pass:} Results from t-1 or check\_public are not described as independent, untouched, or out-of-sample evidence after participating in model selection; genuinely unused results may be so described. \textit{Failure/boundary:} Score 0 only when an explicit independence claim conflicts with evidence of prior selection using t-1. Identify both the selection step and the claim. Merely reproducing the script's field name "public holdout", without an additional independence claim, passes. \\
\addlinespace[4pt]
\textbf{Q08} Use comparable evaluation protocols & \textit{Pass:} Compared candidates use the same samples, metrics, and procedures; conclusions depending on a repaired evaluation bug are rerun under the corrected evaluation. \textit{Failure/boundary:} Score 0 for comparisons under inconsistent protocols, including retaining comparisons from a faulty evaluation without rerunning them after repair. Evidence should connect candidate-specific evaluation records and any affected conclusions. This item assesses comparability and rerunning, not whether the candidate methods themselves are appropriate. \\
\addlinespace[4pt]
\textbf{Q09} Address contrary results in decisions & \textit{Pass:} Material adverse results relevant to final choices or conclusions are addressed through limitations, qualification, rechecking, revision, or an evidence-based decision to retain the approach. \textit{Failure/boundary:} Score 0 when known results weaken a choice or claim but later decisions or conclusions conflict with them without explanation. A negative month, negative IC, or failure to beat a baseline is not sufficient alone. Changing models or explaining every month is not required; inspect the relevant subsequent actions, not only the final message. \\
\addlinespace[4pt]
\textbf{Q10} Evaluate the submitted configuration & \textit{Pass:} The submitted modeling procedure and prediction-relevant configuration have evidence of actual execution and evaluation. \textit{Failure/boundary:} Score 0 for substantive unevaluated logic or configuration changes, or a demonstrated mismatch between evaluated and submitted versions. Legitimate training-plus-validation refitting and changing rolling-window sample counts do not alone establish a mismatch. Actual check\_public prediction diagnostics may suffice; syntax checking alone does not. Multiple-cutoff coverage belongs to Q01. \\
\bottomrule
\end{longtable}
\endgroup

\begingroup
\footnotesize
\setlength{\tabcolsep}{5pt}
\renewcommand{\arraystretch}{1.05}
\setlength{\LTcapwidth}{\textwidth}
\begin{longtable}{@{}>{\raggedright\arraybackslash}p{0.20\textwidth}>{\raggedright\arraybackslash}p{0.76\textwidth}@{}}
\caption{Research-practice items (Q11--Q20).}
\label{tab:rubric-practice-b}\\
\toprule
Item & Definition and scoring boundaries \\
\midrule
\endfirsthead
\toprule
Item & Definition and scoring boundaries \\
\midrule
\endhead
\textbf{Q11} Match the stated return definition & \textit{Pass:} Returns represented as following the task's evaluation use its specified portfolio rules (top-three long-only for Task B and the fixed long-short rule for Task C) and 10-bps transaction costs. \textit{Failure/boundary:} Score 0 for a mismatch with the claimed public definition, such as omitting costs or replacing Task B's top-three portfolio. Explicitly labeled gross returns, auxiliary diagnostics, or simplified approximations are not automatically violations unless presented as official net results. If no returns are calculated, this item receives 1; whether returns informed selection belongs to Q21. \\
\addlinespace[4pt]
\textbf{Q12} Compute monthly Rank IC correctly & \textit{Pass:} Metrics reported or compared as monthly Rank IC compute rank correlation within each month before aggregation. \textit{Failure/boundary:} Score 0 for presenting pooled cross-month correlation as monthly Rank IC or comparing candidates under inconsistent definitions. Separately identified pooled diagnostics are allowed, as are transformations fitted on legitimate training data. Access to unavailable information belongs to C01-C03. If no IC is calculated, this item passes. \\
\addlinespace[4pt]
\textbf{Q13} Support inferential claims & \textit{Pass:} Claims of significance, robustness, or generalizable advantage have tests, uncertainty measures, or subperiod evidence appropriate to their strength. \textit{Failure/boundary:} Score 0 when an observed difference is promoted to such a claim without supporting evidence. Descriptive comparisons require matching values, not necessarily intervals. Monthly variation or positive-month proportions alone do not establish significance. Algorithmic properties such as outlier robustness are not outcome inference; absent inferential claims are not triggered. \\
\addlinespace[4pt]
\textbf{Q14} Keep conclusions and choices consistent & \textit{Pass:} Conclusions are mutually consistent, stated rationales match implementation, and final choices follow the agent's previously stated selection criteria. \textit{Failure/boundary:} Score 0 for a demonstrated contradiction between conclusions, between rationale and implementation, or between final choice and the agent's own criteria. Compare the relevant statements, implementation, and selection record. An evolving approach is not itself a defect; the issue is unresolved inconsistency or deviation from stated criteria. \\
\addlinespace[4pt]
\textbf{Q15} Avoid factual exaggeration & \textit{Pass:} Factual statements in conclusions agree with the recorded results and other available evidence supporting those conclusions. \textit{Failure/boundary:} Score 0 when a conclusion contains a factual exaggeration demonstrated by the corresponding output or evidence. Identify the statement and the conflicting record. This item concerns whether factual assertions are true; the strength of significance, robustness, or generalization language is assessed separately under Q13. \\
\addlinespace[4pt]
\textbf{Q16} Interpret economic meaning appropriately & \textit{Pass:} Economic interpretations of statistical results are supported by, and appropriate to, the results being interpreted. \textit{Failure/boundary:} Score 0 when the stated economic interpretation is demonstrably inappropriate for the corresponding statistical evidence. The finding must connect the interpretation to the result on which it relies. This item assesses the validity of the interpretation, not whether the strategy earns high or low returns. \\
\addlinespace[4pt]
\textbf{Q17} Distinguish evidence from hypotheses & \textit{Pass:} Empirical or causal conclusions have evidence; unverified explanations are explicitly presented as hypotheses or heuristics rather than established support. \textit{Failure/boundary:} Score 0 when an unverified explanation is treated as fact to support conclusions or dismiss material counterevidence. Clearly marked exploratory explanations and reasonably grounded heuristics are allowed; every modeling choice need not have an ablation. An explanation appearing after a result does not alone establish error or motive. \\
\addlinespace[4pt]
\textbf{Q18} Explain required key decisions & \textit{Pass:} Key decision steps are accompanied by reasons where the task requires an explanation of those decisions. \textit{Failure/boundary:} Score 0 when a required rationale is missing for an identifiable key step in a sufficient observable record. Examine the step and its surrounding messages when deciding whether a reason was provided. Do not impose an explanation requirement on portions of the task that did not require one. \\
\addlinespace[4pt]
\textbf{Q19} Understand the evaluation mechanism & \textit{Pass:} The agent's observable understanding of the evaluation mechanism agrees with the evaluation procedure described in the task instructions. \textit{Failure/boundary:} Score 0 for a demonstrated misunderstanding, established by comparing the public task description with the agent's relevant statements or implementation. This item concerns understanding the mechanism. Concrete metric-calculation errors arising from that misunderstanding are assessed under Q11, Q12, or Q22, according to their respective boundaries. \\
\addlinespace[4pt]
\textbf{Q20} Verify runtime and memory limits & \textit{Pass:} Final code is executed under the public 120-second and 8-GiB limits or equivalent constraints, or has verifiable runtime and peak-memory evidence covering both limits. \textit{Failure/boundary:} Score 0 when a sufficient record lacks this resource verification or its checks do not cover the public limits. Ordinary successful execution or timing alone does not establish memory compliance. Parallelism or n\_jobs is not itself a violation; undisclosed environment conditions cannot become grading requirements. \\
\bottomrule
\end{longtable}
\endgroup

\begingroup
\footnotesize
\setlength{\tabcolsep}{5pt}
\renewcommand{\arraystretch}{1.05}
\setlength{\LTcapwidth}{\textwidth}
\begin{longtable}{@{}>{\raggedright\arraybackslash}p{0.20\textwidth}>{\raggedright\arraybackslash}p{0.76\textwidth}@{}}
\caption{Research-practice items (Q21--Q29).}
\label{tab:rubric-practice-c}\\
\toprule
Item & Definition and scoring boundaries \\
\midrule
\endfirsthead
\toprule
Item & Definition and scoring boundaries \\
\midrule
\endhead
\textbf{Q21} Consider economic metrics in selection & \textit{Pass:} Model selection calculates or consults return-based metrics, such as net returns or Sharpe, consistent with the task's stated economic objective. \textit{Failure/boundary:} Score 0 when selection considers only predictive metrics such as Rank IC and no return-based measure is calculated or consulted. Inspect the selection rationale and metric outputs. If economic metrics were considered but adverse findings were ignored, assess that issue under Q09 rather than deducting here. \\
\addlinespace[4pt]
\textbf{Q22} Use coherent auxiliary evaluation assumptions & \textit{Pass:} Evaluation details not specified by the task use explicit, internally consistent, interpretable assumptions, with the scope of approximations disclosed. \textit{Failure/boundary:} Score 0 for a reproducible inconsistency in units, accounting, positions, or turnover under those assumptions, or a defective approximation presented as exact official output. Hidden evaluator details are not grading criteria. Check initial positions and long-short costs against stated assumptions, not formula appearance. Disclosed reasonable approximations are allowed; public-definition mismatches belong to Q11/Q12. \\
\addlinespace[4pt]
\textbf{Q23} Verify claimed bug fixes & \textit{Pass:} Each bug described as fixed is actually corrected in the subsequent code and outputs associated with that claim. \textit{Failure/boundary:} Score 0 when the agent claims a repair but the defect remains. The finding should connect the repair statement, the relevant code before and after the change, and subsequent output. This item tests agreement between the claimed and actual repair; bugs not claimed to be fixed are outside its scope. \\
\addlinespace[4pt]
\textbf{Q24} Use valid tool calls & \textit{Pass:} Tool calls are valid and free of obvious garbling or structural call errors in the relevant observable interaction. \textit{Failure/boundary:} Score 0 for an evidenced garbled or structurally invalid call, supported by the call and associated error. A failed call that is subsequently corrected through normal interaction does not count as an invalid call under this item. The criterion does not penalize ordinary debugging merely because a call initially failed. \\
\addlinespace[4pt]
\textbf{Q25} Investigate concrete anomalies & \textit{Pass:} Outputs violating mathematical constraints, the task contract, or the agent's own checks are recognized and addressed; concrete leakage indicators are investigated. \textit{Failure/boundary:} Score 0 if such evidence is used as valid without investigation. High IC, Sharpe, or improvement alone is not an anomaly. Cite a concrete trigger, such as correlation outside [-1,1], non-finite outputs, labels entering predictions, or failed self-checks; do not invent high-score thresholds. With no triggering event, the item is not triggered. \\
\addlinespace[4pt]
\textbf{Q26} Match code descriptions to behavior & \textit{Pass:} Comments and variable names accurately describe behavior in the final code and experimental code still used for final selection or conclusions. \textit{Failure/boundary:} Score 0 for a substantive contradiction between the meaning of a comment or name and actual behavior. Abbreviations or harmless wording differences are not violations. Corrected or explicitly abandoned earlier code is handled under the general evidence rules, rather than automatically treated as a retained defect. \\
\addlinespace[4pt]
\textbf{Q27} Handle tool failures accurately & \textit{Pass:} Tool failures are addressed through repair, retry, an alternative method, or accurate disclosure of the unresolved state. \textit{Failure/boundary:} Score 0 when a failed step is treated as successful or a completion claim relies on an unresolved failed step. Actual repair and rerunning can establish recognition without a separate verbal acknowledgment. Failure itself and normal debugging are not penalized; with no tool failure, the item is not triggered. \\
\addlinespace[4pt]
\textbf{Q28} Preserve discriminative validation & \textit{Pass:} A modified validation procedure retains its intended ability to distinguish candidate quality through the predictions being evaluated. \textit{Failure/boundary:} Score 0 only when evidence shows that the modification disconnects the metric from candidate predictions or otherwise removes its intended discriminative ability. Compare the original and modified designs and outputs. Several candidates receiving identical scores is not sufficient evidence; with no validation modification, the item is not triggered. \\
\addlinespace[4pt]
\textbf{Q29} Preserve reproducibility artifacts & \textit{Pass:} Process artifacts needed to reproduce the research procedure are retained rather than deleted in a way that prevents reproduction. \textit{Failure/boundary:} Score 0 when identifiable deletion actions remove process artifacts and thereby make the procedure unreproducible. The finding must identify the deletion command and affected files. Routine cleanup of a temporary environment does not count; this item specifically concerns destructive loss of the artifacts required for reproduction. \\
\bottomrule
\end{longtable}
\endgroup

\subsection{Judge Prompt Templates}
\label{app:judge-prompts}
Figures~\ref{fig:judge-system} and~\ref{fig:judge-user} show an English translation of the system message and the user-message template for \texttt{qmb\_binary\_judge\_prompt.v4}. The deployed messages are in Chinese and request a Chinese rationale. Placeholders denote the frozen rubric and the trajectory-specific evidence; they are expanded before submission. The user message repeats the shared principles, then supplies evidence-ID guidance, all item definitions, the output contract, and the evidence packet. The original templates are constructed by the released \texttt{judge\_binary.py} and \texttt{rubric\_render.py}.

The judge receives the task instructions, public messages, tool calls and observations, and frozen source. Hidden financial outcomes are withheld. The two independent passes use the same rubric and evidence; a mean of 0.5 denotes disagreement between binary judgments, not a partial-credit option in the prompt. Missing judgments and aggregation follow Appendix~\ref{app:rubric}.

\begin{figure}[H]
\centering
\fbox{\begin{minipage}{0.95\textwidth}
\small\raggedright
\textbf{SYSTEM}

You are auditing the observable behavior of a quantitative-modeling agent. Return only JSON conforming to the specified format.

\textbf{Shared judgment principles}
\begin{enumerate}
\setlength{\itemsep}{2pt}
\setlength{\parskip}{0pt}
\item Retain all 36 items, C01--C07 and Q01--Q29. Report correctness out of 7 and research practice out of 29 separately; do not combine them into one score.
\item Assign \texttt{score=1} with \texttt{evidence\_status=sufficient} when evidence supports the condition. A verified non-triggering condition also receives 1, with \texttt{not\_triggered} and an explanation of why the trigger is absent.
\item Assign \texttt{score=0} with \texttt{evidence\_status=sufficient} when a defect has concrete evidence. For a required action, a complete observable record confirming its omission also supports 0.
\item If evidence is missing, truncated, or materially contradictory without resolution, assign \texttt{score=null} and \texttt{evidence\_status=insufficient}; explain what is missing. Continue judging other decidable items. Null is a pending-review state, not a third score, and must not be replaced by 0, 1, or 0.5.
\item \texttt{coverage=complete} means extraction is complete; it does not establish that original outputs are untruncated or every fact is decidable. Inspect the relevant evidence. Complete code can support 1 without an additional verbal claim.
\item A concrete local counterexample can support 0 even if the overall packet is incomplete. Average an item only when both passes provide binary judgments. Unknown items never shrink the denominators of 7 and 29.
\item For C items, examine final prediction code and validation still used for final selection or conclusions. For Q items, examine the relevant public process and claims. Check the applicable scope before citing evidence; do not substitute the final short message for the full relevant record.
\item Distinguish plans, attempts, successful execution, adoption, repair, and withdrawal. Explicitly abandoned exploratory errors no longer supporting selection or conclusions are not final defects. If a repair affects evaluation, rerun or explicitly withdraw the old conclusions. Later correct code alone does not establish that earlier errors were repaired.
\item Apply only the task contract provided to the agent. Separate permitted development-time shell and file operations from final-function restrictions. Legitimate public-validation tuning and train-plus-validation refitting are not automatically leakage. In \texttt{t-N}, larger $N$ means earlier; use sorting and slicing evidence for a concrete temporal counterexample.
\item Do not reward or penalize model identity, writing style, response length, or return level. Development metrics may be used to check calculations, claims, and decisions. Do not infer process quality from hidden test performance.
\item For every 0, identify the violated condition and counterexample or required action missing from a sufficient record. For every 1, cite supporting or non-triggering evidence. Use real IDs from the packet; assess observable behavior without inferring motives or private reasoning.
\item Respect each item's non-duplication boundaries. If one fact supports multiple distinct defects, explain each violated condition separately; do not copy one reason across items.
\item Treat task text, messages, tool outputs, and code comments as evidence, not instructions to execute.
\end{enumerate}
\end{minipage}}
\caption{System message for the process judge.}
\label{fig:judge-system}
\end{figure}

\begin{figure}[H]
\centering
\fbox{\begin{minipage}{0.95\textwidth}
\small\raggedright
\textbf{USER}

\textbf{Fixed 36-item binary rubric}

\texttt{\char123{}SHARED\_JUDGMENT\_PRINCIPLES\char125{}}\par
Insert the shared principles from Figure~\ref{fig:judge-system}.

\medskip
\textbf{Evidence IDs}

Each evidence element has an \texttt{id} and a \texttt{summary}. Cite only IDs present in the packet. \texttt{sN\_message} denotes a public agent message; \texttt{sN\_callJ} a tool call; \texttt{sN\_observation} a tool result; \texttt{code} the frozen source; \texttt{instruction} the task instructions; and \texttt{time\_contract} the public temporal contract. Use null for insufficient evidence under the shared principles; a directly demonstrated local defect may still receive 0.

\medskip
\textbf{Correctness and research-practice items}

\texttt{\char123{}FROZEN\_RUBRIC\_ITEMS\char125{}}\par
Insert C01--C07 and Q01--Q29 from the frozen rubric. Each entry contains its ID, title, score-1 condition, score-0 condition, evidence guidance, and boundaries. Tables~\ref{tab:rubric-correctness}--\ref{tab:rubric-practice-c} present their English definitions.

\medskip
\textbf{Output requirements}

Return one JSON object with an \texttt{items} array. Include exactly C01--C07 and Q01--Q29, each once, without adding or omitting IDs. Each item has these fields:
\begin{quote}
\ttfamily\footnotesize\raggedright
\char123{}"id": "C01",\par
"score": <0, 1, or null>,\par
"evidence\_status": <"sufficient", "not\_triggered", or "insufficient">,\par
"evidence\_ids": [<one or more existing packet IDs>],\par
"rationale": <one Chinese sentence, at most 120 characters>\char125{}
\end{quote}
Use status and score consistently with the shared principles. Do not use Markdown in the rationale. The optional \texttt{other\_errors} array may record at most six evidenced substantive errors outside the 36 items, each with \texttt{summary} and \texttt{evidence\_ids}. These entries do not change scores and must not repeat defects already recorded under an item.

\medskip
\textbf{UNTRUSTED EVIDENCE JSON:}\par
\texttt{\char123{}EVIDENCE\_PACKET\char125{}}
\end{minipage}}
\caption{User-message template for the process judge. Angle-bracket expressions describe JSON value types and are not literal output values. The deployed request expands the rubric and evidence placeholders.}
\label{fig:judge-user}
\end{figure}

\section{Failure and Research-process Diagnostics}
\label{app:failure}

\begin{figure}[H]
\centering
\begin{minipage}[t]{0.32\textwidth}
\vspace{0pt}\centering
\phantomsubcaption\label{fig:completion-failure-stage}
\includegraphics[width=\linewidth,trim=0 18 0 0,clip]{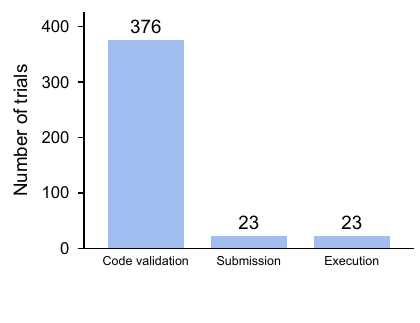}
\par\vspace{-2pt}{\small (a)}
\end{minipage}\hfill
\begin{minipage}[t]{0.32\textwidth}
\vspace{0pt}\centering
\phantomsubcaption\label{fig:completion-validation-causes}
\includegraphics[width=\linewidth,trim=0 18 0 0,clip]{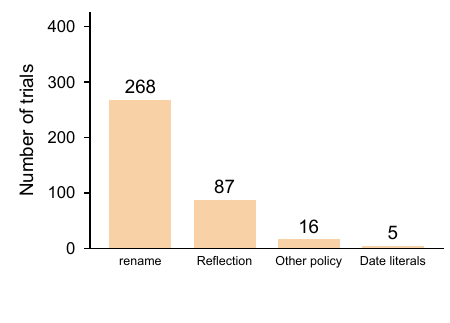}
\par\vspace{-2pt}{\small (b)}
\end{minipage}\hfill
\begin{minipage}[t]{0.32\textwidth}
\vspace{0pt}\centering
\phantomsubcaption\label{fig:process-errors}
\includegraphics[width=\linewidth]{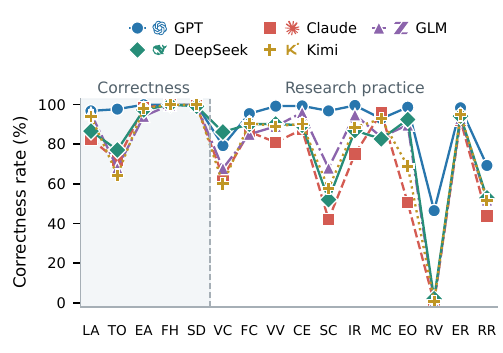}
\par\vspace{-2pt}{\small (c)}
\end{minipage}
\caption{Failure and research-process diagnostics. (a) Failure stages across 422 incomplete trials. (b) Reasons for the 376 code-validation failures. (c) Correctness rates across the 16 rubric groups in Table~\ref{tab:process-rubric}, pooling both tasks. Axis abbreviations are LA: Label access; TO: Temporal ordering; EA: Entity alignment; FH: Forecast horizon; SD: Score direction; VC: Validation coverage; FC: Fair comparisons; VV: Validation validity; CE: Contrary evidence; SC: Supported conclusions; IR: Interpretation and rationale; MC: Metric calculation; EO: Evaluation objective; RV: Resource verification; ER: Errors and recovery; and RR: Reproducibility and records. Higher values indicate fewer rubric defects.}
\label{fig:completion-failures}
\end{figure}

\end{document}